\documentclass[letterpaper]{article}
\usepackage[preprint]{aaai2027}
\usepackage[hyphens]{url}
\usepackage{graphicx}
\usepackage{natbib}
\usepackage{amsmath}
\usepackage{amssymb}
\usepackage{caption}
\usepackage{booktabs}
\usepackage{multirow}
\usepackage{array}
\title{RealHDR: AIGC-Synthesized Realistic Degradations and Radical-Aware DiTs for Color Historical Document Restoration}
\author{
    Huiguo He\textsuperscript{\rm 1}, Ruixiang Ji\textsuperscript{\rm 1}, Jiantao Zhang\textsuperscript{\rm 1}, Cheng Da\textsuperscript{\rm 2}, Kai Wu\textsuperscript{\rm 2}, Lianwen Jin\textsuperscript{\rm 1}\corresponding
}
\affiliations{
    \textsuperscript{\rm 1}South China University of Technology\quad \textsuperscript{\rm 2}Kolors Team, KlingAI Research\\
    hehuiguo@scut.edu.cn, eelwjin@scut.edu.cn
}

\makeatletter
\let\aaai@original@maketitle\@maketitle
\def\@maketitle{%
    \aaai@original@maketitle
    \begin{center}
        \includegraphics[width=1.0\textwidth]{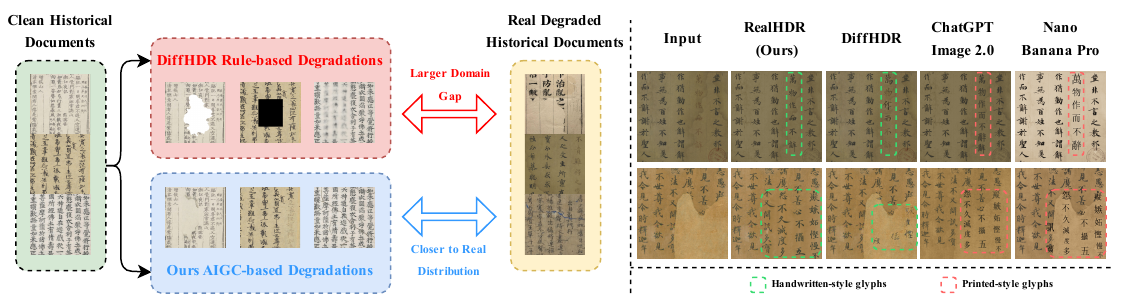}
        \vspace{-20pt}
        \captionof{figure}{\textbf{Overview of RealHDR.} (Left) Our AIGC-based degradations match the distribution of real documents more closely than rule-based ones, and the resulting aligned pairs form the RealDeg-11K dataset. (Right) A radical-aware DiT trained on this dataset recovers accurate character structures while preserving the original appearance, surpassing previous methods.}
        \label{fig:teaser}
    \end{center}
}
\makeatother

\begin{document}

\maketitle

\begin{abstract}
Color historical document restoration aims to recover legible content while preserving the original appearance of aged manuscripts. Progress faces two obstacles. On the data side, paired clean and degraded images do not exist, and rule-based synthesis cannot reproduce the diverse color degradations of real documents. On the model side, existing methods fail to exploit the radical-level structure of complex Chinese characters, so their restorations often lack fidelity. To this end, we present \textbf{RealHDR}, a framework that uses AIGC models to synthesize realistic degradations for color historical document restoration. On the data side, AIGC-based Realistic Degradation Synthesis (\textbf{AIGC-RDS}) adds diverse degradations, removes unreliable edits by quality screening, and restores intact-region consistency by damage-preserving color correction, yielding \textbf{RealDeg-11K} with 11{,}046 training pairs and a 1{,}000-pair synthetic test set. For the model side, a Radical-Aware Diffusion Transformer (\textbf{RA-DiT}) jointly models degraded-document context, target content, and character structure as in-context visual conditions. Since radical features are character-level and position-agnostic, a Spatially Aligned Radical Encoder (\textbf{SARE}) anchors each IDS-supervised feature to its target-character center, grounding it in the restoration region. We further curate \textbf{RealHDR-Bench}, a real-world benchmark of 340 genuinely damaged crops whose target characters are verified through historical literature. AIGC-RDS reduces FID by 47.7\% over rule-based synthesis, and experiments on synthetic and real-world data show that RealHDR sets a new state of the art.
\end{abstract}

\begin{links}
    \link{Code \& Data}{https://github.com/hehuiguo/RealHDR}
\end{links}

\section{Introduction}

Color historical documents preserve textual content together with distinctive ink tones and paper textures. Over time, cracks, stains, fading, erosion, discoloration, and large areas of material loss can obscure characters and disrupt the original appearance, hindering downstream historical document analysis~\cite{assael2022ithaca,sommerschield2023survey,TongGuOCR,JieZi}. Restoration must therefore recover accurate character structures without changing intact regions. This requirement is particularly demanding for historical Chinese documents, where a small error in a damaged stroke can change the identity of a character.

Early diffusion models have made encouraging progress, restoring damaged characters conditioned on target content and location~\cite{yang2025diffhdr}, while later work unifies damage localization, content prediction, and page-level restoration within automated pipelines~\cite{zhang2025autohdr}. However, these methods still face a twofold limitation. First, realistic paired data is infeasible to obtain. Second, existing models fail to exploit the radical-level structure of Chinese characters that restoration requires. Progress is further constrained by evaluation, as tests on real color degradations offer few genuinely damaged samples with verified content.

On the data side, supervised restoration requires paired clean and degraded images, yet such pairs are unavailable because physical deterioration is irreversible. To obtain supervision, existing methods synthesize degradations on clean images using handcrafted pipelines, such as mask-based erosion and damage composition~\cite{li2024diffacr,zhu2024repast} or predefined corruption operators~\cite{yang2025diffhdr,zhang2025autohdr}. Such pipelines cover few patterns and fail to reproduce the complex color degradations of real documents.

In contrast, AIGC image editing models bring broad visual knowledge and strong editing ability~\cite{google2025nanobanana,openai2026gptimage2}, offering a promising way to synthesize realistic and diverse degradations. As shown in Fig.~\ref{fig:teaser}, their outputs match the distribution of real historical documents more closely than rule-based synthesis. However, imperfect instruction following and VAE compression can alter intact content and shift its color, so an edit can look realistic yet fail to align with its clean source at the pixel level. Training on misaligned pairs shifts global color, violating the requirement of preserving original appearance in intact regions.

On the model side, existing HDR methods increasingly leverage document context, yet none of them~\cite{zhu2024repast,yang2025diffhdr,zhang2025autohdr,UniHIR} exploit the radical-level structure of Chinese characters. Visual text methods~\cite{tuo2024anytext,zeng2024textctrl,liu2024glyphbyt5,wang2025glyphmastero} improve glyph rendering but target natural images and do not model radical composition. Since historical Chinese characters are visually similar and often differ by a single radical, recovering the correct character from damaged strokes requires radical-level information beyond context and full-character conditioning.

To address these challenges, we propose \textbf{RealHDR}, to our knowledge the first framework to synthesize realistic degradations for this task with AIGC models. On the data side, we introduce AIGC-based Realistic Degradation Synthesis (\textbf{AIGC-RDS}), which turns misaligned edits into pixel-aligned training pairs. The editor first applies diverse degradations to cover both common and long-tail patterns, and quality screening discards unreliable edits. The core step, damage-preserving color correction, removes global color drift and restores intact regions from the clean reference while preserving the synthesized damage, yielding \textbf{RealDeg-11K} with 11{,}046 training pairs and 1{,}000 synthetic test pairs.

On the model side, to exploit both document context and character structure, we develop a Radical-Aware Diffusion Transformer (\textbf{RA-DiT}). It jointly models degraded crop and rendered target content as in-context visual conditions, allowing each target character to reference the surrounding document during denoising. To complement the VAE content representation, we introduce a Spatially Aligned Radical Encoder (\textbf{SARE}). SARE uses the CCR-CLIP image encoder~\cite{yu2023ccrclip}, supervised by IDS, to capture the radical structure of each target glyph. However, these features are character-level and lack positional information, so injecting them directly can misguide restoration toward the wrong character. SARE resolves this by assigning each feature the RoPE coordinate of its target-character center, aligning every radical representation with the region it should restore.

To make progress measurable under authentic degradations, we further construct \textbf{RealHDR-Bench}. Rather than pursuing scale, it is designed for reliable targets. Every crop contains characters that genuinely require restoration, and each target that is lost to material damage is transcribed only when the surrounding passage agrees with authoritative historical literature. The benchmark provides 340 real color crops with 4{,}026 verified target-character appearances across 1{,}081 character classes, complementing existing evaluations with trustworthy ground truth on real color degradations.

\section{Related Work}

\subsection{Historical Document Restoration}

General document restoration unifies multiple tasks~\cite{zhang2024docres} and mixed degradations~\cite{li2026mmdir} but mainly targets modern documents.
Historical document restoration aims to preserve aged appearance while recovering damaged text. Non-diffusion methods used multispectral processing~\cite{hedjam2013historical}, character-level modeling~\cite{nguyen2019character,LWTformer}, and reference guidance~\cite{zheng2023eagan}. Recent diffusion methods handle richer settings: DiffACR~\cite{li2024diffacr} uses cold diffusion guided by erosion patterns, while RePast~\cite{zhu2024repast} refines restoration from global document context to local regions. DiffHDR~\cite{yang2025diffhdr} restores patches conditioned on target content and location. AutoHDR~\cite{zhang2025autohdr} extends restoration to full pages, while EpiAgent~\cite{zhu2026epiagent} handles inscription rubbings through agentic planning. UniHIR~\cite{UniHIR} unifies damage localization, content prediction, and page restoration.

Since real paired data are unavailable, existing HDR methods use masks derived from erosion patterns or predefined degradation operators. These preserve alignment but cover limited patterns and poorly reproduce complex color damage. General image degradation modeling improves synthetic diversity and realism~\cite{chen2025uddm,rajagopalan2025gendeg,yang2025universaldeg}, but neither localizes damaged characters nor keeps intact regions unchanged. Thus, neither approach yields realistic, aligned training pairs for historical document restoration.

\begin{figure*}[t]
    \centering
    \includegraphics[width=1.0\textwidth]{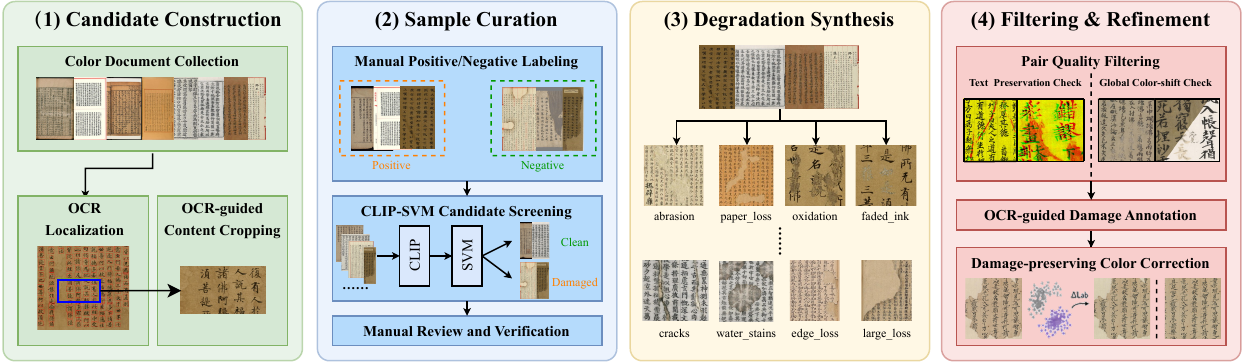}
    \vspace{-16pt}
    \caption{\textbf{Overview of the RealDeg-11K construction pipeline.} The pipeline runs in four stages. Candidate Construction collects color pages from four sources and crops text-rich regions guided by OCR localization. Sample Curation selects clean crops with a CLIP-SVM classifier and a final manual review. Degradation Synthesis (AIGC-RDS) applies an image editing model to add diverse and realistic degradations to each clean crop. Filtering and Refinement then rejects unreliable edits, removes global color drift, and restores intact regions from the clean crop while preserving the synthesized damage, yielding the aligned clean and degraded pairs that form RealDeg-11K.}
    \label{fig:dataset-pipeline}
    \vspace{-8pt}
\end{figure*}

\subsection{Visual Text Generation and Editing}

Visual text generation and editing first focused on explicit spatial and appearance control. AnyText~\cite{tuo2024anytext} integrates glyph, position, and masked image conditions, whereas TextCtrl~\cite{zeng2024textctrl} separates glyph structure from text style for flexible editing. Subsequent methods improve character representation through customized text encoders~\cite{liu2024glyphbyt5}, local character and global text features~\cite{wang2025glyphmastero}, glyph-aware multimodal diffusion~\cite{gao2026vitype}, unified multimodal context~\cite{ma2026umtext}, and glyph- and style-aware latent diffusion for handwriting~\cite{DiffInk}. More recently, diffusion Transformers and visual prompting have emerged as a trend toward stronger global and conditional modeling~\cite{peebles2023dit,kong2025dpir,xie2026textflux}. 
However, these methods mainly generate or edit complete text in natural images. While structure-aware representations have been explored for Chinese text recognition~\cite{yu2023ccrclip,MSA2}, restoring damaged historical glyphs requires spatially aligned radical guidance beyond full-character conditioning.

\section{RealDeg-11K Dataset}

Supervised restoration requires paired clean and degraded images, but such pairs are unavailable for historical documents because deterioration is irreversible. Existing methods therefore synthesize paired training data from clean images~\cite{wang2021realesrgan,HarmonyText}. Rule-based synthesis~\cite{li2024diffacr,yang2025diffhdr} produces well-aligned pairs but covers only a limited range of patterns and fails to reproduce realistic color degradations. AIGC image editing~\cite{google2025nanobanana,openai2026gptimage2} generates more diverse and realistic degradations, but it may introduce unintended translation, scaling, and global color shifts. As shown in Fig.~\ref{fig:dataset-pipeline}, our four-stage pipeline constructs candidate crops, curates clean samples, synthesizes realistic degradations, rejects geometrically inconsistent edits, and corrects residual color shifts to produce aligned training pairs.

\subsection{Candidate Construction}

We first \textbf{collect} 8{,}728 color pages from four sources (Yongle Dadian, Dunhuang manuscripts, M5HisDoc~\cite{shi2023m5hisdoc}, and MTHv2~\cite{ma2020mthv2}), excluding grayscale scans and paintings. We then run the single-character OCR model~\cite{shi2025hisdoc1b} for \textbf{OCR localization} and apply \textbf{OCR-guided content cropping} to segment each image into text-rich regions. The crops follow unified size constraints: at most 2{,}048~px per side and 3.74~MP in area, at least 720~px per side, and at least 15 character boxes per crop. Dense pages are split further so that characters remain legible, and Yongle Dadian pages are divided into their left and right columns. This stage yields tens of thousands of candidate crops.

\subsection{Sample Curation}

Because many candidate crops remain blurred, stained, or otherwise low in quality, we curate a clean subset in three steps. We first perform \textbf{manual positive/negative labeling} on 500 positive and 500 negative crops, extract CLIP ViT-B/32 features~\cite{radford2021clip}, and train an SVM classifier~\cite{cortes1995svm} with an RBF kernel. At a confidence threshold of $0.95$, the \textbf{CLIP-SVM screening} selects 3{,}014 high-confidence clean candidates from the full candidate pool. A final \textbf{manual review and verification} removes 359 residual false positives, yielding 2{,}655 verified clean crops for degradation synthesis. On these crops, we further manually correct the OCR character boxes and glyph labels. This provides accurate character positions and identities for rendering the content condition.

\subsection{Degradation Synthesis}

AIGC-RDS applies an image editing model (Nano Banana Pro~\cite{google2025nanobanana}) to synthesize realistic degradations on each clean crop. The degradations come from a pool of fourteen types, including water damage, paper loss, edge loss, oxidation, ink fading, cracks and creases, fragmentation, and abrasion. For each crop we sample four to six degradations to cover both common and long-tail patterns, and we force the output resolution to match the input so that intact regions stay spatially aligned. Applying this process to the 2{,}655 clean crops yields 13{,}275 candidate pairs.

\subsection{Filtering and Refinement}

Raw edits are not yet reliable pairs, so we clean and align them in two stages. \textbf{Pair quality filtering} first discards unreliable edits. A \textbf{text-preservation check} runs the same OCR model~\cite{shi2025hisdoc1b} with RANSAC~\cite{fischler1981ransac} geometric verification to detect displacement, scaling, or rewriting of non-target characters, and a \textbf{global color-shift check} uses tile-level LAB $\Delta E$ to reject severe color drift. These checks remove 1{,}229 candidates and retain 12{,}046 valid pairs. \textbf{OCR-guided damage annotation (ODA)} then locates each damaged region automatically, flagging characters whose OCR reading changes across the pair or whose ink shows visible damage. This yields the target characters and a coarse damage mask. \textbf{Damage-preserving color correction (DPCC)} uses this mask to remove the mild color offset while preserving the damage. We estimate a global Lab shift from reliable pixels outside the mask using a robust median and apply it to the edited image, yielding a color-matched edit $\tilde{x}_d$. We then composite $x_0\odot(1-\alpha)+\tilde{x}_d\odot\alpha$, where $x_0$ is the clean crop and $\alpha$ is the damage mask after slight dilation and Gaussian feathering. Pixels outside the feathered mask thus exactly match the clean crop, while the damaged regions keep their synthesized appearance. More details are provided in the supplementary material.

\subsection{Dataset Statistics and Splits}
\label{sec:dataset_statistics}

\noindent\textbf{Statistics and splits.}
The pipeline yields 12{,}046 valid pairs from 2{,}655 verified clean crops, divided into 11{,}046 training pairs and a 1{,}000-pair synthetic test set. Splitting is performed by clean GT crop, so all degradation variants derived from the same crop remain in one split, and each degraded crop in the test set retains a pixel-aligned clean reference.

\noindent\textbf{Coverage and diversity.}
RealDeg-11K draws from four collections, whose shares of the 12,046 pairs range from 15.6\% (Yongle Dadian) to 30.0\% (Dunhuang manuscripts), so no single collection dominates training. It further covers fourteen degradation types, ranging from common patterns such as water damage and ink fading to long-tail composite patterns such as ink bleeding with grime, exposing the model to both frequent and rare degradations. Full source and per-type statistics are in the supplementary material.

\begin{figure}[t]
    \centering
    \includegraphics[width=1.0\columnwidth]{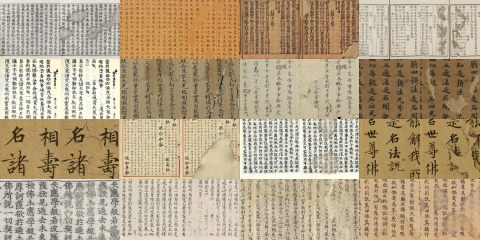}
    \vspace{-16pt}
    \caption{Qualitative samples from RealDeg-11K, covering diverse document appearances and degradation patterns.}
    \label{fig:dataset-samples}
    \vspace{-4pt}
\end{figure}

\noindent\textbf{Qualitative samples.}
Fig.~\ref{fig:dataset-samples} shows representative pairs from RealDeg-11K. The examples cover diverse document appearances and degradation patterns, including stains, fading, cracks, abrasion, oxidation, and material loss.

\begin{table}[t]
    \centering
    \resizebox{\columnwidth}{!}{%
    \begin{tabular}{lccc}
        \toprule
        \textbf{Degradation Synthesis} & \textbf{Synthesis Type} & \textbf{FID}$\downarrow$ & \textbf{KID}$\downarrow$ \\
        \midrule
        DiffHDR~\cite{yang2025diffhdr} & Rule-based & 198.2771 & 11.1217 \\
        \textbf{AIGC-RDS (Ours)} & AIGC-based & \textbf{103.6437} & \textbf{2.4638} \\
        \bottomrule
    \end{tabular}}

    \vspace{-4pt}
    \caption{Comparison of degradation realism. Both methods use the same clean crops and real damaged references. KID values are scaled by $100$ for readability.}
    \label{tab:degradation-realism}
    \vspace{-10pt}
\end{table}

\section{RealHDR Method}

\begin{figure}[t]
    \centering
    \includegraphics[width=1.0\columnwidth]{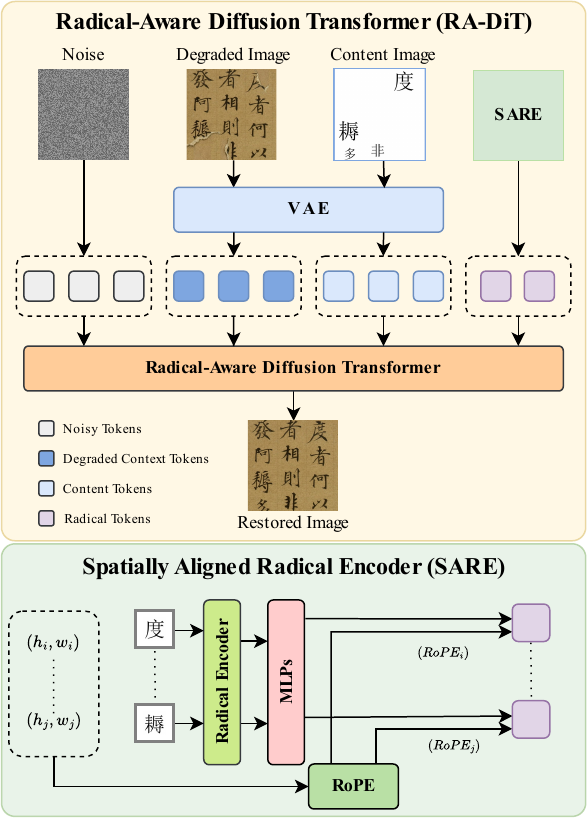}
    \vspace{-16pt}
    \caption{\textbf{Overview of the proposed RealHDR.} RA-DiT processes noisy latent tokens with the degraded crop, rendered target content, and radical-aware character tokens concatenated into the key and value streams. The noisy, degraded, and content streams share the native FLUX spatial grid. SARE extracts IDS-supervised structural features with CCR-CLIP, projects them with an MLP, and assigns each radical token the RoPE coordinate of its target-character center, enabling noisy-latent queries to attend to fine radical cues at the corresponding region.}
    \label{fig:method}
    \vspace{-8pt}
\end{figure}

\subsection{Task Formulation}

Given a degraded color crop $x_d\in\mathbb{R}^{H\times W\times 3}$ with $K$ target characters, RealHDR predicts a clean crop $\hat{x}_0$. The restored crop should recover the correct glyphs while preserving the intact text and background. Following prior settings~\cite{yang2025diffhdr,zhang2025autohdr}, the identity and location of each target character are provided at inference. We render the standard glyphs at their annotated locations and sizes on a white canvas to obtain the content image $x_c$. We also map the center of the $k$-th target character to the FLUX token grid and denote its coordinate by $p_k=(0,c_k^y,c_k^x)$. The leading dimension follows the native FLUX image-token identifier and remains zero, while $(c_k^y,c_k^x)$ specifies the spatial center. The content image and character centers specify the restoration regions without requiring an explicit mask as model input.

\begin{table*}[t]
    \centering
    \resizebox{\textwidth}{!}{%
    \begin{tabular}{ll ccc ccc ccc}
        \toprule[1.25pt]
        \multirow{2}{*}{\textbf{Method}} &
        \multirow{2}{*}{\textbf{Venue}} &
        \multicolumn{3}{c}{\textbf{In-Domain}} &
        \multicolumn{3}{c}{\textbf{OOD}} &
        \multicolumn{3}{c}{\textbf{Overall}} \\
        \cmidrule(lr){3-5}\cmidrule(lr){6-8}\cmidrule(lr){9-11}
        & &
        \textbf{FID}$\downarrow$ & \textbf{KID}$\downarrow$ & \textbf{ACC}$\uparrow$ &
        \textbf{FID}$\downarrow$ & \textbf{KID}$\downarrow$ & \textbf{ACC}$\uparrow$ &
        \textbf{FID}$\downarrow$ & \textbf{KID}$\downarrow$ & \textbf{ACC}$\uparrow$ \\
        \midrule

        DiffHDR~\cite{yang2025diffhdr} & AAAI 2025
        & 40.5925 & 1.6802 & 0.5687
        & 50.5651 & 0.8573 & 0.8018
        & 34.7652 & 1.1128 & 0.6408 \\

        AutoHDR~\cite{zhang2025autohdr} & ACL 2025
        & 38.2104 & 1.4191 & 0.5565
        & 49.5986 & 0.7854 & 0.8042
        & 33.0619 & 0.9198 & 0.6331 \\

        UniHIR~\cite{UniHIR} & ACL 2026
        & 59.9313 & 2.9387 & 0.4835
        & 56.4776 & 0.9433 & 0.6517
        & 47.5273 & 1.7707 & 0.5355 \\

        \textbf{RealHDR (Ours)} & --
        & \textbf{29.3285} & \textbf{1.0127} & \textbf{0.8517}
        & \textbf{43.4553} & \textbf{0.7654} & \textbf{0.9149}
        & \textbf{28.0212} & \textbf{0.8044} & \textbf{0.8761} \\

        \bottomrule
    \end{tabular}
    }

    \vspace{-4pt}
    \caption{Quantitative comparison on RealHDR-Bench for the In-Domain subset (219 crops), the OOD subset (121 crops from a held-out source), and Overall (340 crops). KID is scaled by $100$, and the best result in each column is bolded.}
    \label{tab:sota-main}
    \vspace{-10pt}
\end{table*}

\subsection{Radical-Aware Diffusion Transformer}

As illustrated in Fig.~\ref{fig:method}, RA-DiT builds on the FLUX diffusion transformer~\cite{blackforestlabs2024flux}. It adopts key/value-only condition-token concatenation~\cite{tan2024ominicontrol,DreamStory}, while retaining native FLUX positional coordinates. RA-DiT uses degraded-document, target-content, and spatially aligned radical-aware conditions with an empty prompt.

Let $T_{\mathrm{txt}}$ denote the encoded empty-prompt tokens and $T_{\mathrm{noise}}$ the tokens of the current noisy latent $z_t$. The VAE encoder $\mathcal{E}$ maps $x_d$ and $x_c$ to $T_{\mathrm{deg}}$ and $T_{\mathrm{content}}$, while SARE produces radical-aware character tokens $T_{\mathrm{rad}}$. The text and noisy-latent tokens form the query stream, and the restoration conditions are appended only to the key and value streams:
\begin{equation}
\begin{aligned}
Q&=[Q_{\mathrm{txt}};\,Q_{\mathrm{noise}}],\\
K'&=[K_{\mathrm{txt}};\,K_{\mathrm{noise}};\,K_{\mathrm{deg}};\,K_{\mathrm{content}};\,K_{\mathrm{rad}}],\\
V'&=[V_{\mathrm{txt}};\,V_{\mathrm{noise}};\,V_{\mathrm{deg}};\,V_{\mathrm{content}};\,V_{\mathrm{rad}}].
\end{aligned}
\end{equation}
The attention output is
\begin{equation}
O=\mathrm{softmax}\!\left(\frac{Q{K'}^{\top}}{\sqrt{d}}\right)V',
\end{equation}
where $d$ is the feature dimension. The noisy-latent queries can therefore attend to document context, target content, and radical-aware structure throughout denoising.

We use the native spatial RoPE of FLUX~\cite{su2024roformer}. At grid location $(i,j)$, the noisy, degraded-document, and target-content tokens all use the coordinate $(0,i,j)$. Sharing the same coordinate system preserves pixelwise correspondence across these three spatial streams.

\subsection{Spatially Aligned Radical Encoder}

As shown in Fig.~\ref{fig:method}, SARE comprises radical encoding (\textbf{RE}), which extracts and projects CCR-CLIP features, and spatial alignment (\textbf{SA}), which assigns each resulting token the RoPE coordinate of its target-character center.

Although $x_c$ provides the complete target glyphs, its VAE tokens may lose fine character structure. For the $k$-th target character, SARE encodes its glyph image $g_k$ with the CCR-CLIP image branch $\mathcal{R}_{\mathrm{img}}$. Its pretraining aligns glyph images with IDS descriptions to capture character components and their spatial relations~\cite{yu2023ccrclip}. A three-layer MLP $\phi$ projects the feature to the transformer width:
\begin{equation}
e_k = \phi\big(\mathcal{R}_{\mathrm{img}}(g_k)\big),\qquad T_{\mathrm{rad}}=\{e_k\}_{k=1}^{K}.
\end{equation}
This representation transfers IDS-supervised structure without requiring IDS annotations in RealHDR. Each $e_k$ is a compact character-level token complementary to the spatial VAE tokens. We assign $e_k$ the coordinate of its corresponding character center:
\begin{equation}
\pi(e_k)=p_k=(0,c_k^y,c_k^x).
\end{equation}
The shared coordinate system allows noisy-latent queries to associate each radical-aware feature with its target region.

\subsection{Training Objective}

RA-DiT is trained with the standard flow-matching objective~\cite{lipman2023flow,esser2024sd3}. Given the clean latent $z_0=\mathcal{E}(x_0)$, we sample $\epsilon\sim\mathcal{N}(0,I)$ and $t\sim\mathcal{U}(0,1)$. The noisy latent is obtained by interpolation:
\begin{equation}
z_t=(1-t)z_0+t\epsilon.
\end{equation}
The model predicts the velocity $\epsilon-z_0$ under the conditions $\mathcal{C}=\{T_{\mathrm{txt}},T_{\mathrm{deg}},T_{\mathrm{content}},T_{\mathrm{rad}}\}$. The training objective is
\begin{equation}
\mathcal{L}=\mathbb{E}_{t,\epsilon}\big\|\,v_\theta(z_t,t,\mathcal{C})-(\epsilon-z_0)\,\big\|_2^2,
\end{equation}
where $v_\theta$ denotes the velocity predicted by RA-DiT. We compute the loss over the full crop.

\begin{table}[t]
    \centering
    \resizebox{\columnwidth}{!}{%
    \begin{tabular}{llccc}
        \toprule[1.25pt]
        \textbf{Model} & \textbf{Training Data} &
        \textbf{FID}$\downarrow$ & \textbf{KID}$\downarrow$ & \textbf{ACC}$\uparrow$ \\
        \midrule
        \multirow{2}{*}{DiffHDR~\cite{yang2025diffhdr}}
        & Rule-based & 40.7620 & 1.7523 & 0.4788 \\
        & \textbf{AIGC-based (Ours)} & \textbf{33.9087} & \textbf{1.1926} & \textbf{0.6906} \\
        \midrule
        \multirow{2}{*}{\textbf{RealHDR (Ours)}}
        & Rule-based & 34.6325 & 1.2478 & 0.6819 \\
        & \textbf{AIGC-based (Ours)} & \textbf{28.0212} & \textbf{0.8044} & \textbf{0.8761} \\
        \bottomrule
    \end{tabular}}

    \vspace{-4pt}
    \caption{Cross-model generalization on RealHDR-Bench with the same clean GT pool and recipe; only degradation synthesis and model vary (KID $\times 100$).}
    \label{tab:cross-model}
    \vspace{-10pt}
\end{table}

\section{Experiments}

\subsection{Experimental Setup}

\noindent\textbf{Evaluation datasets.}
We train RealHDR on RealDeg-11K and evaluate it on its 1{,}000-pair synthetic test set. For real-world evaluation, we curate \textbf{RealHDR-Bench}, which contains 340 genuinely damaged color document crops from Dunhuang manuscripts, additional library collections, MTHv2, Yongle Dadian, and M5HisDoc. Dunhuang manuscripts account for a larger proportion because their severe damage provides more valid restoration targets. For each crop, we annotate the locations and identities of target characters and verify characters obscured by damage against historical resources. Since aligned clean ground truth is unavailable, we select 1{,}467 style-matched clean crops from other intact regions of the same books or scrolls as references for distributional evaluation (see supplementary material).

\noindent\textbf{Evaluation metrics.}
We report Fr\'{e}chet Inception Distance (FID)~\cite{heusel2017fid}, Kernel Inception Distance (KID)~\cite{binkowski2018mmd}, and target-character recognition accuracy (ACC). FID and KID assess distributional fidelity, while ACC computes top-1 micro-averaged accuracy on cropped target characters using the frozen HisDoc1B recognizer~\cite{shi2025hisdoc1b}. All metrics use full crops with a shared protocol and reference set (see supplementary material).

\noindent\textbf{Human evaluation.}
Nine raters (6 male, 3 female, familiar with historical documents) assess all 340 RealHDR-Bench crops in a blinded pairwise study (3{,}060 votes per comparison). Each trial shows the damaged input, target content, and two randomly ordered restorations. Participants select A, B, or a tie for glyph correctness and visual coherence.

\noindent\textbf{Implementation details.}
RA-DiT is initialized from FLUX.1-dev~\cite{blackforestlabs2024flux}. We train rank-16 LoRA adapters at $1024\times1024$ for 40K steps with 20 inference steps (further details in the supplementary material).

\begin{figure}[t]
\centering
\includegraphics[width=1.0\columnwidth]{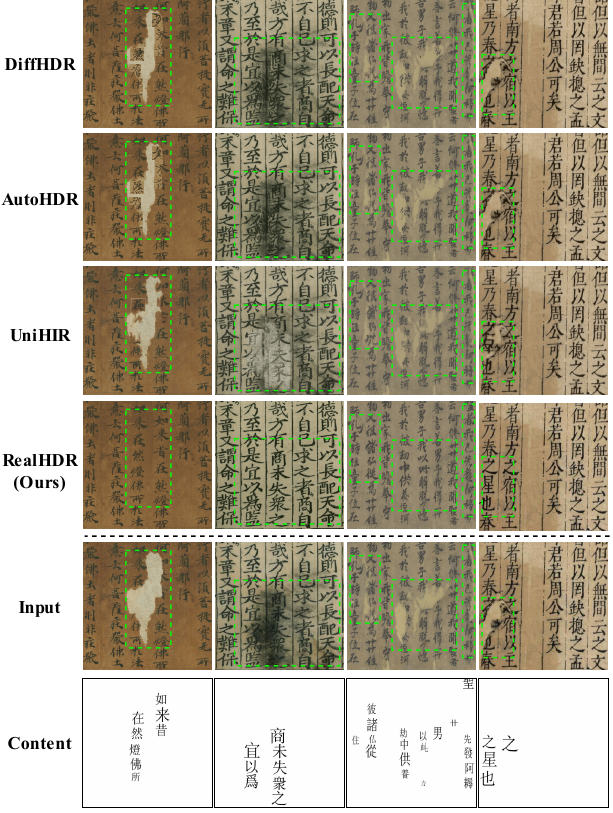}
\vspace{-18pt}
\caption{Qualitative comparison with existing approaches on real-world historical document degradations. Green boxes indicate the regions to be restored.}
\label{fig:comparison}
\vspace{-12pt}
\end{figure}

\subsection{Comparison with State-of-the-Art Methods}

We compare RealHDR with the official checkpoints of DiffHDR~\cite{yang2025diffhdr}, AutoHDR~\cite{zhang2025autohdr}, and UniHIR~\cite{UniHIR}. To isolate restoration from localization and content errors, all methods receive ground-truth content and location; for UniHIR, we evaluate its restoration branch using annotated blue markers (details in the supplementary material).

\noindent\textbf{Quantitative comparison.}
As shown in Tab.~\ref{tab:sota-main}, RealHDR achieves the best overall FID, KID, and ACC on RealHDR-Bench, with a 15.2\% FID reduction and a 23.53 percentage point ACC gain over the best competitor. UniHIR uses damage regions from its own localization module, so the externally provided markers in our unified evaluation differ from its native inputs, which may explain its lower performance. To test source-level generalization, we split the benchmark into an In-Domain subset and an OOD subset whose source pages never appear in training. On In-Domain crops, RealHDR leads by a large margin (ACC 0.8517 vs.\ 0.5687). On the OOD subset, the two strongest competitors reach approximately 0.80 ACC, higher than on In-Domain crops, yet RealHDR still reaches 0.9149 and achieves the lowest FID (43.4553) and scaled KID (0.7654). RealHDR's lead across all three metrics on held-out sources suggests that the gain is not explained by memorizing the training sources alone.

\noindent\textbf{Model generalization.}
To evaluate the model independently of our own training data and benchmark, we retrain both DiffHDR and RealHDR on the external HDR28K set built from DiffHDR's data. With the training data fixed to isolate the model, RealHDR raises ACC from 0.7741 to 0.8341 while matching FID and improving LPIPS (see supplementary material). On RealHDR-Bench, RealHDR improves ACC over DiffHDR under both training-data settings and lowers FID and KID under AIGC-based training (Tab.~\ref{tab:cross-model}).

\noindent\textbf{Qualitative comparison.}
Fig.~\ref{fig:comparison} further shows that RealHDR restores clearer glyphs while preserving the surrounding appearance. In the first example, where a large vertical region is missing, competing methods leave pale blocks or incomplete strokes, whereas RealHDR reconstructs the target characters and maintains the brown, mottled paper texture, highlighting our advantage in jointly recovering textual structure and document appearance. The blinded pairwise study corroborates these observations (Tab.~\ref{tab:user-study}): against all baselines, RealHDR achieves win rates of 84.2\%--93.0\% for glyph correctness and 70.2\%--82.9\% for visual coherence, confirming strong glyph fidelity and visual coherence under genuine damage.

\begin{table}[t]
    \centering
    {\footnotesize
    \resizebox{\columnwidth}{!}{%
    \begin{tabular}{lcccccc}
        \toprule[1.25pt]
        \multirow{2}{*}{\textbf{Baseline}} &
        \multicolumn{3}{c}{\textbf{Glyph Correctness (\%)}} &
        \multicolumn{3}{c}{\textbf{Visual Coherence (\%)}} \\
        \cmidrule(lr){2-4}\cmidrule(lr){5-7}
        & \textbf{Win} & \textbf{Tie} & \textbf{Lose}
        & \textbf{Win} & \textbf{Tie} & \textbf{Lose} \\
        \midrule
        DiffHDR~\cite{yang2025diffhdr} & \textbf{84.22} & 12.55 & 3.24 & \textbf{70.20} & 21.76 & 8.04 \\
        AutoHDR~\cite{zhang2025autohdr} & \textbf{86.57} & 10.98 & 2.45 & \textbf{71.86} & 21.57 & 6.57 \\
        UniHIR~\cite{UniHIR} & \textbf{93.04} & 4.90 & 2.06 & \textbf{82.94} & 13.63 & 3.43 \\
        \bottomrule
    \end{tabular}}}

    \vspace{-4pt}
    \caption{Blinded pairwise user study on RealHDR-Bench. Win, Tie, and Lose rates are reported for glyph correctness and visual coherence.}
    \label{tab:user-study}
    \vspace{-10pt}
\end{table}

\subsection{Effectiveness of RealDeg-11K}

\noindent\textbf{Degradation realism.}
To isolate degradation realism from differences in document content and source domains, we construct both synthetic sets from the same clean ground-truth crop pool and compare their damage-centered local regions with genuine damaged regions from RealHDR-Bench. Specifically, we randomly sample 10{,}000 degraded images from each synthesis approach and use all 340 real damaged crops as the reference distribution. As shown in Tab.~\ref{tab:degradation-realism}, AIGC-RDS reduces FID by 47.7\% and KID by 77.8\% relative to the rule-based synthesis of DiffHDR, indicating a substantially smaller feature-distribution gap to real historical-document degradations. In a blinded human evaluation (five raters, 500 crops per method), AIGC-RDS scores 3.3/5 vs.\ 1.7/5 for rule-based synthesis (see supplementary material).

\noindent\textbf{Data generalization.}
Beyond intrinsic realism, we test whether RealDeg-11K trains stronger restoration models. From the same 2{,}655 clean crops, we build 11{,}046 training pairs with either rule-based synthesis or AIGC-RDS, and train both DiffHDR ($512\times512$) and RealHDR ($1024\times1024$) at their native resolutions while keeping each model's training setup fixed. On RealHDR-Bench (Tab.~\ref{tab:cross-model}), replacing rule-based synthesis with AIGC-RDS lowers DiffHDR's FID from 40.7620 to 33.9087, reduces KID by 31.9\%, and raises ACC from 0.4788 to 0.6906; for RealHDR, it lowers FID from 34.6325 to 28.0212, reduces KID by 35.5\%, and raises ACC from 0.6819 to 0.8761. These consistent gains across both architectures confirm that the richer, more realistic degradations of RealDeg-11K provide a model-agnostic advantage beyond our own model.

\begin{figure}[t]
    \centering
    \includegraphics[width=1.0\columnwidth]{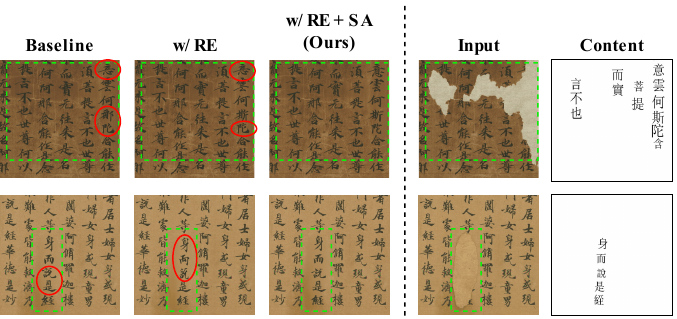}
    \vspace{-16pt}
    \caption{Qualitative ablation of radical encoding and spatial alignment. Green boxes mark target regions, while red circles highlight incorrectly restored glyphs.}
    \label{fig:ablation_RE_SA}
\end{figure}

\begin{table}[t]
    \centering
    {\LARGE
    \resizebox{\columnwidth}{!}{%
    \begin{tabular}{ccccccccc}
        \toprule[1.25pt]
        \multicolumn{2}{c}{\textbf{Components}} &
        \multicolumn{4}{c}{\textbf{Synthetic Test Set}} &
        \multicolumn{3}{c}{\textbf{RealHDR-Bench}} \\
        \cmidrule(lr){1-2}\cmidrule(lr){3-6}\cmidrule(lr){7-9}
        \textbf{RE} & \textbf{SA} &
        \textbf{LPIPS}$\downarrow$ & \textbf{FID}$\downarrow$ &
        \textbf{KID}$\downarrow$ & \textbf{ACC}$\uparrow$ &
        \textbf{FID}$\downarrow$ & \textbf{KID}$\downarrow$ &
        \textbf{ACC}$\uparrow$ \\
        \midrule
        -- & -- & 0.0277 & 3.7792 & 0.0254 & 0.7349 & 29.2665 & 0.8782 & 0.8122 \\
        \checkmark & -- & 0.0273 & 3.7055 & 0.0187 & 0.7039 & 29.2313 & 0.8381 & 0.8323 \\
        \checkmark & \checkmark &\textbf{ 0.0245}& \textbf{3.4889} & \textbf{0.0158} &
        \textbf{0.7592}  & \textbf{28.0212} & \textbf{0.8044} & \textbf{0.8761} \\
        \bottomrule
    \end{tabular}}}

    \vspace{-4pt}
    \caption{Ablation of radical encoding (RE) and spatial alignment (SA) on synthetic and real test sets (KID $\times 100$).}
    \label{tab:model-ablation}
    \vspace{-12pt}
\end{table}

\subsection{Ablation Study}

\begin{figure}[t]
    \centering
    \includegraphics[width=0.8\columnwidth]{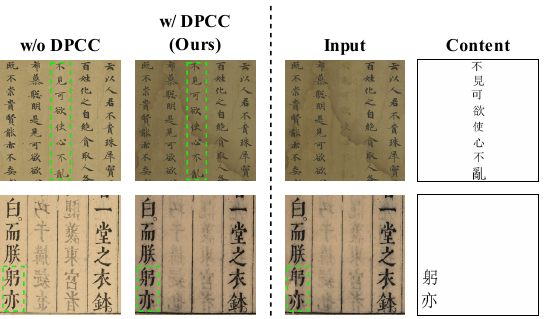}
    \vspace{-6pt}
    \caption{Qualitative ablation of DPCC (green: targets).}
    \label{fig:ablation_syn}
    \vspace{-6pt}
\end{figure}

\noindent\textbf{Data-pipeline ablation.}
Damage-preserving color correction (DPCC) removes global color drift and restores intact regions from the clean reference while preserving the synthesized damage. Tab.~\ref{tab:data-pipeline} isolates this step with the model and training setup fixed. On RealHDR-Bench, it lowers FID from 37.3519 to 28.0212 and scaled KID from 0.9651 to 0.8044, and raises ACC from 0.7948 to 0.8761. We attribute this gain to the full-crop flow-matching loss: without DPCC, color offsets across large intact regions may contribute disproportionately to the objective and divert model capacity from the small damaged glyphs, whereas DPCC removes this residual so that supervision concentrates on the genuine damage. Fig.~\ref{fig:ablation_syn} agrees, as the DPCC-trained model reproduces the clean paper tone instead of the residual tint left by the raw edit. Thus realistic degradation synthesis alone is insufficient, and pairwise color alignment is essential.

\noindent\textbf{Model-component ablation.}
We ablate the radical encoder (RE) and RoPE-based spatial alignment (SA) from a condition-token baseline under identical settings. The baseline uses the degraded crop and content image as visual condition streams on the native FLUX grid but omits radical-aware character tokens. As shown in Tab.~\ref{tab:model-ablation}, RE alone raises ACC on RealHDR-Bench from 0.8122 to 0.8323 while keeping FID nearly unchanged, yet it slightly lowers synthetic-set ACC from 0.7349 to 0.7039: without spatial anchoring the radical tokens carry no target coordinates and can be attended to at the wrong regions. Assigning each token the coordinate of its character center resolves this ambiguity and improves both splits, reaching FID 28.0212 and ACC 0.8761 on RealHDR-Bench and the best LPIPS of 0.0245 and ACC of 0.7592 on the synthetic set. Fig.~\ref{fig:ablation_RE_SA} shows the same trend: the baseline leaves an ambiguous radical, RE recovers coarse structure, and only the full model with SA renders the correct glyph at its target region. Overall the full model reduces scaled KID from 0.8782 to 0.8044 and improves ACC by 6.39 percentage points, showing that center-based spatial alignment is necessary for IDS-supervised structural representations to yield consistent gains across both splits.

\begin{table}[t]
    \centering
    {\scriptsize
    \begin{tabular}{lccc}
        \toprule[1.25pt]
        \textbf{Variant} & \textbf{FID}$\downarrow$ &
        \textbf{KID}$\downarrow$ & \textbf{ACC}$\uparrow$ \\
        \midrule
        w/o DPCC & 37.3519 & 0.9651 & 0.7948 \\
        w/ DPCC (\textbf{Ours}) & \textbf{28.0212} & \textbf{0.8044} & \textbf{0.8761} \\
        \bottomrule[1.25pt]
    \end{tabular}}

    \vspace{-4pt}
    \caption{Ablation of DPCC on RealHDR-Bench under identical inputs and fixed components (KID $\times 100$).}
    \label{tab:data-pipeline}
    \vspace{-15pt}
\end{table}

\section{Conclusion}

This paper presented \textbf{RealHDR}, a framework for color historical document restoration. Within this framework, AIGC-RDS improves the realism of synthetic degradations and produces \textbf{RealDeg-11K}. For restoration, RA-DiT captures the surrounding document context, while SARE provides structural guidance for complex Chinese characters. To support evaluation on genuinely damaged documents, we further introduced \textbf{RealHDR-Bench}. Extensive synthetic and real experiments validate RealHDR's effectiveness and each key component's contribution. Together, these contributions advance color historical document restoration toward greater realism and structural fidelity, providing a stronger foundation for the digital preservation of cultural heritage.

\section*{Acknowledgments}
This work was supported in part by the Postdoctoral Fellowship Program (Grade B) of the China Postdoctoral Science Foundation under Grant No. GZB20260386; the China Postdoctoral Science Foundation under Grant No. 2026M791625; the Natural Science Foundation of Guangdong Province under Grant No. 2026A1515012038; the National Natural Science Foundation of China under Grant No. 62476093; the High Performance Computing Platform at South China University of Technology; and KlingAI.

\bibliography{references}

\clearpage
\appendix
\twocolumn[
\begin{center}
    {\Large\bfseries Supplementary Material\par}
\end{center}
\vspace{1em}
]
\setcounter{figure}{0}
\setcounter{table}{0}
\setcounter{equation}{0}
\renewcommand{\thefigure}{S\arabic{figure}}
\renewcommand{\thetable}{S\arabic{table}}
\renewcommand{\theequation}{S\arabic{equation}}

This supplementary material contains four sections. \textit{RealDeg-11K Construction Details} presents the dataset construction and statistics. \textit{Additional Experimental Details} describes RealHDR-Bench, the evaluation protocols, and the implementation settings. \textit{Additional Experimental Results} reports the controlled HDR28K results, comparisons with commercial image editors, and a font-likeness study, and provides further qualitative comparisons and ablations. Finally, \textit{Limitations} discusses the limitations of RealHDR.

\section{RealDeg-11K Construction Details}
\label{supp:realdeg-construction}

The main paper presents the four stages of the RealDeg-11K construction pipeline. This section describes the selection criteria, intermediate statistics, and quality controls for each stage.

\subsection{Candidate Construction}

\noindent\textbf{Source collection and color screening.}
We collect historical document images from Yongle Dadian, Dunhuang manuscripts, M5HisDoc~\cite{shi2023m5hisdoc}, and MTHv2~\cite{ma2020mthv2}. We retain color images and exclude grayscale scans, binary images, and paintings. This screening is necessary because RealHDR targets degradations involving paper tone, ink color, oxidation, and stains, which cannot be learned reliably from grayscale material. The resulting pool contains 8{,}728 source images. Table~\ref{tab:source-trace} reports the source composition and the number of curated clean crops obtained from each collection.

\noindent\textbf{OCR-guided cropping.}
We apply a single-character OCR model~\cite{shi2025hisdoc1b} to localize text before cropping. This strategy retains text-rich regions and excludes large blank margins. Every retained image or crop contains at least 15 character boxes. Its longer side is at most 2{,}048 pixels, its area is at most 3.74 megapixels, and each side is at least 720 pixels whenever the source dimensions permit.

For general pages, images exceeding either size limit are cropped around OCR text regions. We merge character intervals along the longer page axis when they are separated by at most 360 pixels and add a 96-pixel margin around each resulting text extent. An otherwise size-compliant page with at least 120 detected character boxes is also passed through this OCR-guided procedure, using a stricter per-axis crop limit of 1{,}440 pixels to keep individual characters legible. Candidate crops may overlap by at most 50\% of the smaller crop area. This allowance preserves text near crop boundaries while limiting redundant samples.

Yongle Dadian requires a separate layout rule because its pages often contain two dense vertical panels. We locate a left--right split from the gap between two detected red frames when available; otherwise, we use the largest gap between OCR-box centers within the central 35--65\% of the page width. Each side containing at least 15 character boxes is cropped to its OCR extent with an 80-pixel margin, expanded to the minimum size when possible, and resized toward $2\times$ while respecting the dimension, area, and minimum-size constraints. This preserves the original reading structure and prevents the characters from becoming too small. Candidate construction produces 54{,}497 images in total, including 48{,}510 OCR-guided crops, 18 images retained without cropping, and 5{,}969 Yongle panel crops.

\begin{table}[t]
    \centering
    {\small
    \begin{tabular*}{\columnwidth}{@{\extracolsep{\fill}}lrrr@{}}
        \toprule
        \textbf{Source} &
        \shortstack{\textbf{Collected}\\\textbf{Images}} &
        \shortstack{\textbf{Clean}\\\textbf{Crops}} &
        \shortstack{\textbf{Final Pairs}\\\textbf{(Train/Test)}} \\
        \midrule
        Yongle Dadian & 3{,}233 & 411 & 1{,}727 / 157 \\
        Dunhuang manuscripts & 2{,}107 & 786 & 3{,}308 / 309 \\
        M5HisDoc & 1{,}917 & 672 & 2{,}921 / 259 \\
        MTHv2 & 1{,}471 & 786 & 3{,}090 / 275 \\
        \midrule
        Total & 8{,}728 & 2{,}655 & 11{,}046 / 1{,}000 \\
        \bottomrule
    \end{tabular*}}

    \vspace{-4pt}
    \caption{Source composition of RealDeg-11K. We report the collected source images, verified clean crops, and final training/test pairs from each collection. One source image may yield multiple clean crops, and each clean crop may generate multiple degradation pairs.}
    \label{tab:source-trace}
\end{table}

\subsection{Sample Curation}

\noindent\textbf{Definition of a clean crop.}
A clean crop must contain legible historical text and preserve the color appearance of its source. We reject a crop when degradation removes strokes, obscures glyph structure, or makes any character difficult to recognize. Typical causes include severe stains, material loss, strong blur, and occlusion. We also exclude abnormal exposure, incomplete crops, and content outside the target domain. This conservative criterion prevents defects in the restoration targets from being learned as desirable outputs.

\noindent\textbf{CLIP and SVM screening.}
We manually label 500 positive and 500 negative crops. We then extract and normalize 512-dimensional CLIP ViT-B/32 features~\cite{radford2021clip}. An SVM~\cite{cortes1995svm} with an RBF kernel separates clean crops from unsuitable ones. For large images, we aggregate features from at most 16 overlapping tiles. This procedure retains local evidence of blur, stains, and text clarity that may disappear when the full image is reduced to a single thumbnail.

We use a confidence threshold of 0.95 to favor precision over recall in the positive set. Predictions below this threshold are placed in an uncertain pool rather than accepted automatically. This screening selects 3{,}014 high-confidence clean candidates for final verification.

\noindent\textbf{Final manual verification.}
Reviewers inspect the 3{,}014 candidates and remove 359 residual false positives based on text legibility, paper integrity, color quality, crop completeness, and domain relevance. This review yields 2{,}655 verified clean crops. Reviewers also correct the OCR output for these crops. They adjust each bounding box to enclose one character, remove boxes on punctuation, stains, and blank regions, and correct recognition errors. The verified boxes and glyph labels provide accurate character positions and identities for rendering the content condition of each training pair. The initial manual labels supervise the classifier, while the final review verifies the selected candidates.

\subsection{Degradation Synthesis}

\begin{figure*}[t]
    \centering
    \includegraphics[width=\textwidth]{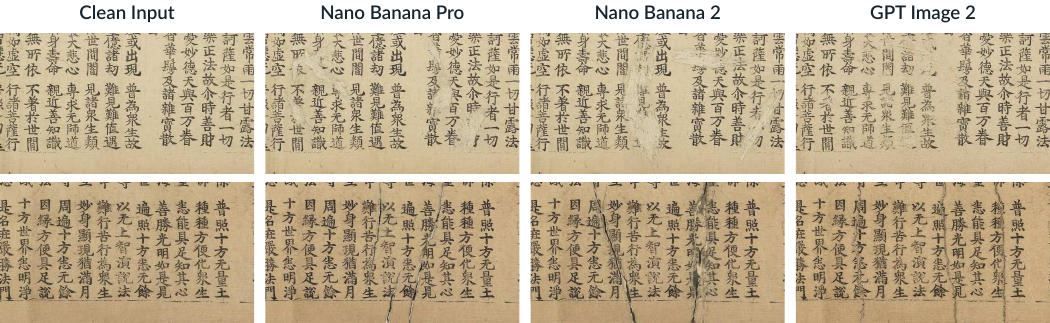}
    \caption{Cross-editor applicability in two matched cases. Each row uses the same clean crop and prompt across all three editors.}
    \label{fig:editor-generalization}
\end{figure*}

\noindent\textbf{Generation strategy.}
To select the image editor for AIGC-RDS, we compare three editors under the common filtering protocol detailed in the following subsection. On the same 500 clean crops and sampled degradation prompts, Nano Banana Pro~\cite{google2025nanobanana} retained 472 valid outputs (94.4\%), compared with 459 (91.8\%) for Nano Banana 2 and 121 (24.2\%) for GPT Image 2 (Table~\ref{tab:editor-selection}). This high retention reduces both regeneration cost and selection bias caused by discarding structurally inconsistent edits. The matched examples in Figure~\ref{fig:editor-generalization} illustrate cross-editor applicability under identical inputs.

The 94.4\% retention rate of Nano Banana Pro in this controlled comparison is higher than the 90.74\% observed over the full production run. This difference likely reflects both sampling variation from the smaller matched subset and the stochasticity of AIGC editing. Moreover, the production run contains 13{,}275 edits spanning the full diversity of source images and degradation prompts, including more difficult long-tail cases. We therefore use the controlled experiment to compare editors under identical inputs, while the full-corpus rate characterizes the retention of the production pipeline. Based on this controlled comparison, we adopt Nano Banana Pro as the image editor in AIGC-RDS because it achieves the highest valid-output rate under identical inputs. More broadly, Table~\ref{tab:editor-selection} shows that the same prompt construction and filtering protocol produces valid outputs across all three editors, demonstrating that AIGC-RDS is not tied to a specific editor, although the choice of editor substantially affects generation efficiency.

\noindent\textbf{Human evaluation of degradation realism.}
Since automatic metrics such as FID and KID do not always align with human perception, we further conduct a blinded human evaluation with five raters who are first shown genuine historical-document degradations as reference. Each rater scores 500 degraded crops per synthesis method on a 1--5 realism scale without knowing the source method. As reported in Table~\ref{tab:editor-selection}, all three AIGC editors achieve substantially higher realism than rule-based synthesis (3.3 for Nano Banana Pro, 3.3 for Nano Banana 2, and 3.4 for GPT Image 2 vs.\ 1.7 for rule-based synthesis), consistent with our FID and KID results. These scores also indicate that a weaker editor mainly reduces the valid-output rate, whereas retained pairs remain comparably realistic across editors.

\begin{table}[t]
    \centering
    {\small
    \setlength{\tabcolsep}{3.5pt}
    \begin{tabular*}{\columnwidth}{@{\extracolsep{\fill}}lrrrrr@{}}
        \toprule
        \textbf{Method} & \textbf{Valid} & \textbf{Text} & \textbf{Color} & \textbf{Valid} & \textbf{Realism}$\uparrow$ \\
        & & \textbf{shift} & \textbf{shift} & \textbf{rate} & \textbf{(1--5)} \\
        \midrule
        Nano Banana Pro & 472 & 2 & 26 & \textbf{94.4\%} & 3.3 \\
        Nano Banana 2 & 459 & 3 & 38 & 91.8\% & 3.3 \\
        GPT Image 2 & 121 & 361 & 18 & 24.2\% & \textbf{3.4} \\
        \midrule
        Rule-based & -- & -- & -- & -- & 1.7 \\
        \bottomrule
    \end{tabular*}}

    \vspace{-4pt}
    \caption{Editor comparison on 500 matched clean crops and prompts, together with blinded human realism ratings (1--5 scale, 5 raters, 500 crops per method). Text-shift counts indicate outputs with excessive displacement, scaling, or rewriting of the original text; color-shift counts indicate outputs with severe global paper-color drift. The valid-output rate uses all 500 cases as its denominator.}
    \label{tab:editor-selection}
\end{table}

\begin{figure*}[t]
    \centering
    \includegraphics[width=\textwidth]{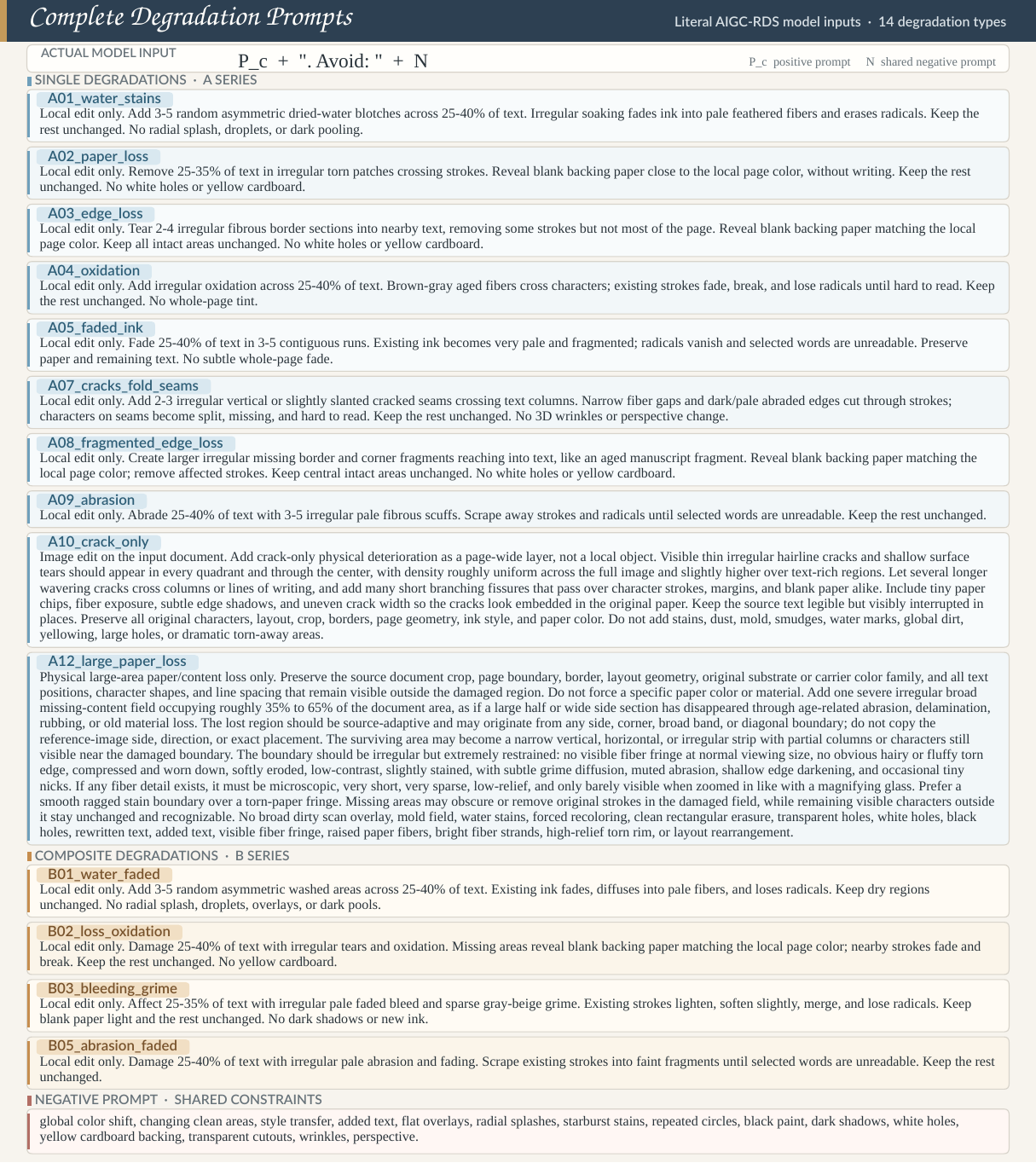}
    \caption{\textbf{Complete AIGC-RDS prompt set and input construction.} Exact prompts are shown for all fourteen degradation types, with single degradations in the A series and related composites in the B series. For each clean crop, the selected category prompt $P_c$ and shared negative prompt $N$ are combined as $P_c+\texttt{". Avoid:"}+N$. The former specifies the damage, spatial extent, and content to preserve; the latter suppresses global color shifts, geometric changes, added text, and unrelated artifacts. The crop and composed prompt are then sent to the image editor.}
    \label{fig:complete-prompts}
\end{figure*}

\noindent\textbf{Prompt pool and generation protocol.}
The prompt pool contains fourteen degradation types. The taxonomy is grounded in recurring physical deterioration and image-level degradation documented in historical-document analysis and paper-conservation guidance~\cite{sulaiman2019degraded,guild2018caring,cci1995storing}. Figure~\ref{fig:complete-prompts} provides the complete model inputs. The production code submits the clean crop together with the selected prompt. If the editor returns a different resolution, the output is resized to the input resolution using Lanczos interpolation followed by mild Gaussian smoothing before quality control.

Across the 2{,}655 clean crops, we generate 13{,}275 candidate edits. The number of candidate edits per crop ranges from four to six, with an average of five, while their degradation types are randomly sampled from the fourteen-type pool. Multiple instances increase appearance diversity without requiring additional clean sources. The pool covers common physical damage and long-tail degradation patterns. Single degradation types improve interpretability, while composite types capture aging processes that coexist in real documents. Table~\ref{tab:degradation-pool} lists all fourteen configurations.

\subsection{Filtering and Refinement}

\noindent\textbf{Pair quality filtering.}
Matching the output resolution to the input is insufficient for supervised restoration. An image editor may still displace characters, alter intact glyphs, or shift the global paper color. We therefore apply two complementary filters. The text preservation check uses character correspondences from the HisDoc1B OCR model~\cite{shi2025hisdoc1b} and RANSAC~\cite{fischler1981ransac} to estimate a robust geometric transformation. It rejects edits with excessive displacement, scaling, or widespread changes to preserved text. The global color shift check measures Lab $\Delta E$ for image tiles and the spatial extent of shifted tiles. It rejects severe color drift across the image because such drift cannot be corrected safely without altering the synthesized degradation.

Together, the two filters remove 1{,}229 candidates from 13{,}275 raw outputs and retain 12{,}046 valid pairs (90.74\%). The subsequent DPCC stage corrects only mild color offsets. This separation prevents color correction from concealing unreliable edits.

\noindent\textbf{OCR-guided damage annotation.}
OCR-guided damage annotation (ODA) identifies repair targets and constructs a coarse damage mask without manual review. We process ordinary degradations and cracks separately because regional processing may suppress thin crack signals.

For ordinary degradations, we first apply character OCR to both images and match the resulting boxes using their spatial overlap and center distance. This step identifies missing or changed readings while accounting for small localization errors. We then remove the global RGB and grayscale offsets before computing pixel residuals. This prevents a shift in paper tone from being mistaken for local damage. For grayscale values in $[0,255]$, clean target pixels below 155 are treated as ink. A missing character is retained directly. A changed reading requires supporting residual evidence, while an unchanged reading requires stronger evidence of ink fading, color change, or a localized paper patch. This joint decision reduces false targets caused by OCR errors.

After selecting the targets, we combine their character regions with an adaptive residual map for paper damage. This step captures damage that extends beyond the character boxes. Morphological smoothing converts the union into closed regions that resemble manual lasso annotations and provide a stable mask for DPCC. We protect intact glyph strokes and remove isolated dots, thin lines, and border fragments to avoid masking unrelated content.

Pure crack degradations (A10) use a dedicated procedure. We detect dark line components directly from the aligned pair. A component is retained if its span is at least 30 pixels and at least 1.5 times the median character size. This scale criterion removes short artifacts caused by paper texture or glyph edges. Characters crossed by the retained cracks become repair targets. The mask follows the dilated crack lines instead of filling the surrounding region, which preserves nearby intact content. Both procedures produce the coarse damage mask $M$ used by DPCC and store the repair target characters in the annotation. We render these characters in a reference font at their annotated positions to form the training content condition. This design matches the inference setting.

\noindent\textbf{Damage-preserving color correction.}
Damage-preserving color correction (DPCC) removes global color drift and restores clean pixels in intact regions while preserving the synthesized damage. It takes a clean target $x_0$, an edited image $x_{\mathrm{edit}}$, and the coarse damage mask $M$ produced automatically by ODA, requiring no manual annotation. Because pixels outside the feathered mask revert to $x_0$, unintended edits outside $M$ are also removed instead of introducing unannotated supervision.

To estimate the global color shift reliably, DPCC first dilates $M$ to exclude damaged regions and their immediate surroundings, and omits narrow border margins. Among the remaining pixels, it discards the 30\% with the largest residuals so that missed cracks or faint stains do not bias the estimate. It then computes the per-channel median CIE Lab shift from $x_{\mathrm{edit}}$ to $x_0$ and clips each channel to $[-4, 4]$. This bound permits mild tone alignment while preventing excessive color changes.

Applying this shift to $x_{\mathrm{edit}}$ produces the globally corrected edit $\tilde{x}_d$. DPCC then derives a soft compositing weight $\alpha$ directly from $M$. Specifically, it dilates $M$ with an odd square kernel of size $k$ (0.4\% of the shorter image side, clamped to $[5, 15]$ pixels) and smooths the result with a Gaussian filter of standard deviation $\max(1.5, k/3)$. The final degraded image is computed as
\begin{equation}
    x_d = x_0 \odot (1-\alpha) + \tilde{x}_d \odot \alpha.
\end{equation}
By construction, pixels with $\alpha=0$ match $x_0$ exactly, pixels inside $M$ retain the color-corrected degradation, and the feathered band prevents visible seams along the mask boundary. Across all 12{,}046 pairs, no pixel outside the feathered support differs from $x_0$, and 98.1\% of pixels outside $M$ match $x_0$ exactly in RGB. The mean absolute RGB error relative to $x_0$ drops from 12.04 to 4.61 on the $[0, 255]$ scale. DPCC thus eliminates spurious supervision from unintended color shifts while preserving localized degradations for restoration training.

\subsection{Dataset Statistics, Packaging, and Splits}

\noindent\textbf{Sample package.}
Each paired sample contains a clean target, a degraded image, a repair mask, a rendered content condition, and structured annotation files. The annotation records the image dimensions, character boxes, repair targets, and mask statistics. Each degraded sample also stores its degradation code and generation configuration for traceability. Source identifiers link every clean crop to its original document image. This information supports source-level auditing and ensures that crop names are not treated as independent pages.

\noindent\textbf{Final split.}
The 12{,}046 valid pairs are divided into 11{,}046 training pairs and 1{,}000 synthetic test pairs. Splitting is performed by clean GT crop, so all degradation instances derived from the same crop remain in one subset. This design prevents the model from observing the texture, layout, and glyph arrangement of a test crop during training. Each test image retains a pixel-aligned clean target for reference-based evaluation.

\noindent\textbf{Data availability.}
The annotations, data splits, degradation metadata, and reconstruction tools for RealDeg-11K and RealHDR-Bench will be released upon publication. Source document images remain subject to the licenses and copyrights of their original providers. Where redistribution is not permitted, we will provide source identifiers and acquisition instructions rather than the images themselves.

\section{Additional Experimental Details}
\label{supp:experimental-details}

\subsection{RealHDR-Bench Construction}

\begin{figure}[t]
    \centering
    \begin{minipage}[t]{0.495\columnwidth}
        \centering
        \includegraphics[width=\linewidth,trim=15 10 15 10,clip]{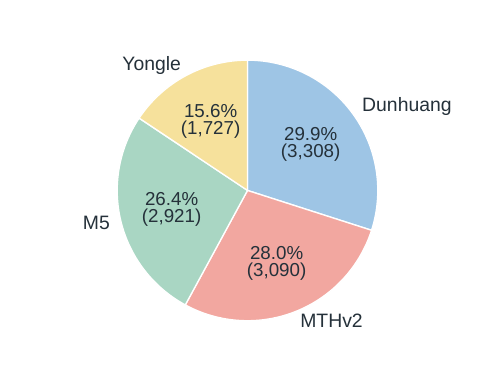}\\[-2pt]
        \small\textbf{(a)} RealDeg-11K training set
    \end{minipage}\hfill
    \begin{minipage}[t]{0.495\columnwidth}
        \centering
        \includegraphics[width=\linewidth,trim=15 4 5 4,clip]{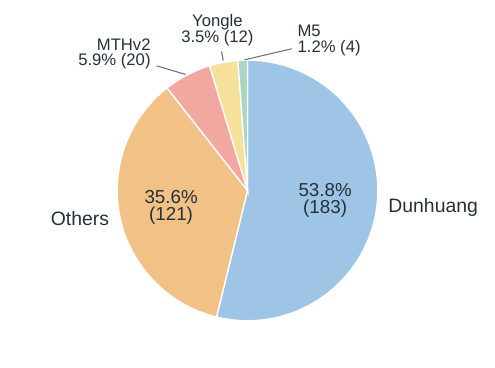}\\[-2pt]
        \small\textbf{(b)} RealHDR-Bench
    \end{minipage}
    \caption{Source composition of the synthetic training set and real-world benchmark. Counts and percentages are reported for each source. M5 denotes M5HisDoc, and Others denotes the additional library collections. The 340 benchmark crops derive from 147 source samples.}
    \label{fig:source-distribution}
\end{figure}

\noindent\textbf{Source and case selection.}
RealHDR-Bench contains 340 genuinely damaged color historical-document crops from 147 source samples across M5HisDoc, MTHv2, Dunhuang manuscripts, Yongle Dadian, and additional library collections. A source sample may yield multiple benchmark crops. Figure~\ref{fig:source-distribution} reports the source composition of the benchmark and contrasts it with that of the synthetic training set. We retain a crop only if it contains at least one character that requires restoration. Each crop preserves the surrounding text and paper context, which are essential for assessing structural coherence and texture naturalness.

Verifiable provenance is also required. We retain only material with an identifiable source, because characters lost through material damage must be recovered by matching the surrounding passage to authoritative historical literature. Material with untraceable provenance is excluded.

\begin{table*}[t]
    \centering
    {\small
    \setlength{\tabcolsep}{7pt}
    \begin{tabular}{cllrr}
        \toprule
        \textbf{Code} & \textbf{Category} & \textbf{Description} & \textbf{Train} & \textbf{Test} \\
        \midrule
        A01 & Water damage & Water stains and spreading tide marks & 830 & 72 \\
        A02 & Paper loss & Local loss of the paper carrier & 769 & 71 \\
        A03 & Edge loss & Missing content near page boundaries & 824 & 71 \\
        A04 & Oxidation & Browning and nonuniform paper aging & 908 & 71 \\
        A05 & Ink fading & Reduced ink density and stroke visibility & 831 & 71 \\
        A07 & Cracks and creases & Cracks, folds, and seam-like damage & 827 & 71 \\
        A08 & Fragmentation & Fragmented paper with irregular missing edges & 807 & 71 \\
        A09 & Abrasion & Surface wear and rubbed ink or paper & 869 & 71 \\
        A10 & Page-wide cracks & Thin crack lines spanning the page without material loss & 912 & 74 \\
        A12 & Large-area loss & Large-area loss of the paper carrier and content & 922 & 73 \\
        B01 & Water and fading & Water damage combined with faded ink & 664 & 71 \\
        B02 & Loss and oxidation & Paper loss combined with oxidation & 662 & 71 \\
        B03 & Bleeding and grime & Ink bleeding combined with dust and grime & 548 & 71 \\
        B05 & Abrasion and fading & Surface abrasion combined with faded ink & 673 & 71 \\
        \midrule
        \multicolumn{3}{c}{\textbf{Total}} & \textbf{11{,}046} & \textbf{1{,}000} \\
        \bottomrule
    \end{tabular}}

    \vspace{-4pt}
    \caption{Degradation configurations used by AIGC-RDS.}
    \label{tab:degradation-pool}
\end{table*}

\noindent\textbf{Character annotation and verification.}
Annotators draw and verify one bounding box for each character. They remove boxes on punctuation, stains, and blank regions, then manually transcribe and verify every retained character. A character is marked as a restoration target if its strokes are incomplete or too unclear for reliable reading.

When material loss has removed a character, the annotator searches for a sufficiently long surrounding passage in historical text resources. We use Shidian Guji,\footnote{\url{https://www.shidianguji.com}} CBETA,\footnote{\url{https://www.cbeta.org}} and the Chinese Text Project.\footnote{\url{https://ctext.org}} A candidate transcription is accepted only if the surrounding text agrees with the image. If no reliable source is found, the ambiguous target is excluded. This policy prevents uncertain textual guesses from entering the evaluation ground truth. Characters that remain identifiable from their visible strokes can be transcribed directly.

Across the 340 crops, RealHDR-Bench contains 4{,}026 verified target character appearances from 1{,}081 character classes. Counts are computed by crop, so a physical character may be counted more than once when crops overlap.

\begin{table}[ht]
    \centering
    {\small
    \begin{tabular*}{\columnwidth}{@{\extracolsep{\fill}}lccc@{}}
        \toprule
        \textbf{Method} & \textbf{FID}$\downarrow$ & \textbf{LPIPS}$\downarrow$ & \textbf{ACC}$\uparrow$ \\
        \midrule
        DiffHDR~\cite{yang2025diffhdr} & 0.7499 & 0.0384 & 0.7741 \\
        \textbf{RealHDR (Ours)} & \textbf{0.7484} & \textbf{0.0364} & \textbf{0.8341} \\
        \bottomrule
    \end{tabular*}}

    \vspace{-4pt}
    \caption{Controlled comparison on the official HDR28K split using the same training set and full-crop evaluation protocol. Both models are trained on the official HDR28K training split, so the comparison isolates the effect of the restoration model.}
    \label{tab:hdr28k-controlled}
\end{table}

\noindent\textbf{Source-matched clean references.}
The original undamaged pages are unavailable. We therefore construct a source-matched reference set for distributional evaluation. For each damaged crop, we randomly sample nonoverlapping candidate patches of the same size from other regions of the same page. Reviewers retain intact patches that best match the paper color, texture, printing or writing style, and overall appearance.

\begin{figure}[t]
    \centering
    \includegraphics[width=\columnwidth]{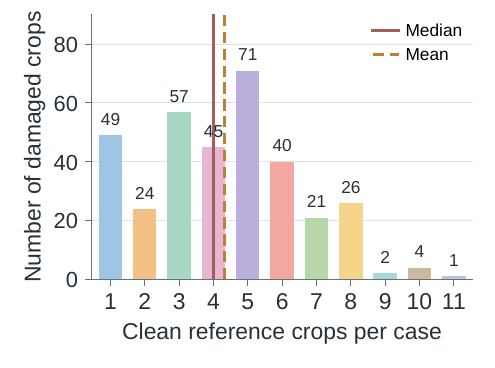}
    \caption{Distribution of same-page clean references in RealHDR-Bench. With no paired ground truth for genuine damage, 1{,}467 intact crops from other regions of the same pages form a source-matched reference set for FID and KID. Bars show reference-set sizes across 340 damaged crops; vertical lines mark the mean (4.31) and median (4).}
    \label{fig:reference-distribution}
\end{figure}

This process yields 1{,}467 clean reference crops for FID and KID. Figure~\ref{fig:reference-distribution} reports their complete per-case distribution: each of the 340 damaged crops is matched with one to eleven same-page clean references, with a mean of 4.31 and a median of 4. These references are neither pixel-aligned targets nor paired ground truth; collectively, they characterize the intact appearance of the matched source. Using multiple references captures natural within-page variation and reduces dependence on any single manually selected surrogate patch.

\noindent\textbf{Ground truth and benchmark independence.}
RealHDR-Bench does not provide the original undamaged appearance or a true damage mask. We therefore evaluate it using distributional metrics, target-character recognition, and blinded human judgments. The benchmark contains real damaged pages, while the training pairs are synthesized from separate clean crops. No training crop is reused as a benchmark image, which keeps the two sets independent.

\subsection{Metric and Comparison Protocols}

FID~\cite{heusel2017fid} and KID~\cite{binkowski2018mmd} are computed from the 2,048-dimensional pool3 features of Inception-v3 using \texttt{pytorch-fid}.\footnote{\url{https://github.com/mseitzer/pytorch-fid}} For the synthetic test set, the 1{,}000 paired clean crops form the reference distribution. For RealHDR-Bench, the 1{,}467 source-matched intact crops described above form the reference distribution. When evaluating the In-Domain and OOD subsets, we use the corresponding source-matched references for each subset.

KID uses the unbiased squared MMD estimator with $k(x,y)=(x^{\top}y/2048+1)^3$. We average 100 estimates, each computed from a random subset of 100 samples. ACC crops each manually annotated target character box from the restored output, feeds it to the frozen recognition model and weights released with HisDoc1B~\cite{shi2025hisdoc1b}, and computes top-1 accuracy micro-averaged over all 4{,}026 targets on RealHDR-Bench. Although this OCR model assists pair filtering and damage flagging during data curation, ACC is not circular: all training character labels are manually corrected, the restoration model is supervised solely by flow-matching loss toward clean crops with no OCR signal, and our blinded human study provides an OCR-free cross-check. LPIPS is reported only for test sets with pixel-aligned clean targets. All metrics are computed from complete model outputs without replacing intact regions.

\noindent\textbf{Model comparison.}
For the main comparison, we use the official checkpoints of DiffHDR~\cite{yang2025diffhdr}, AutoHDR~\cite{zhang2025autohdr}, and UniHIR~\cite{UniHIR}. Every method receives the same ground-truth target content and bounding boxes, from which any required masks are derived. For UniHIR, we evaluate only its appearance-restoration branch and draw the annotated target regions in its blue-marker input format rather than using self-predicted markers, excluding errors from automatic localization and content prediction. In the cross-model comparison on RealHDR-Bench (Tab.~\ref{tab:cross-model} of the main paper), both data settings use the same 2{,}655 clean crops and 11{,}046 training pairs, with each architecture trained at its native resolution ($512\times512$ for DiffHDR and $1024\times1024$ for RealHDR).

\begin{table}[t]
    \centering
    {\small
    \begin{tabular}{lccc}
        \toprule
        \textbf{Method} & \textbf{ACC}$\uparrow$ & \textbf{FID}$\downarrow$ & \textbf{KID}$\downarrow$ \\
        \midrule
        GPT Image 2 & 0.524 & 36.2 & 1.42 \\
        Nano Banana Pro & 0.864 & 33.6 & 1.26 \\
        \textbf{RealHDR (Ours)} & \textbf{0.876} & \textbf{28.0} & \textbf{0.80} \\
        \bottomrule
    \end{tabular}}

    \vspace{-4pt}
    \caption{Comparison with commercial image editors on RealHDR-Bench. Both editors are applied zero-shot using the same degraded crops and aligned content images. KID is scaled by $100$.}
    \label{tab:editor-baselines}
    \vspace{-6pt}
\end{table}

\begin{figure*}[t]
    \centering
    \includegraphics[width=\textwidth]{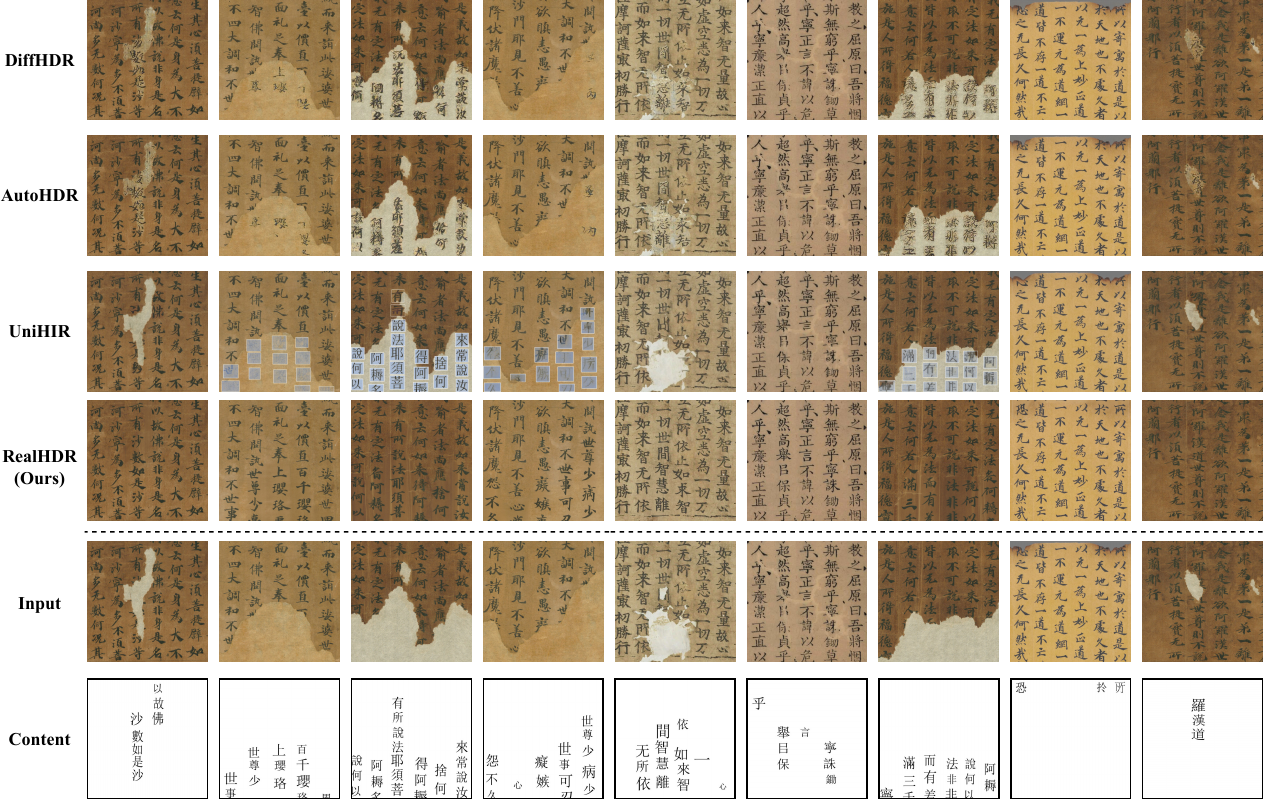}
    \caption{Additional qualitative comparison on RealHDR-Bench. Each column shows one test case. The lower rows provide the damaged input and rendered target content. Green boxes mark the restoration regions.}
    \label{fig:supp-sota}
\end{figure*}

\noindent\textbf{Commercial image editors.}
We further compare RealHDR with two commercial image editors, GPT Image 2~\cite{openai2026gptimage2} and Nano Banana Pro~\cite{google2025nanobanana}, applied zero-shot to all 340 RealHDR-Bench crops. Each query supplies two aligned images: the damaged crop as the sole base image and visual reference, and the cropped rendered content image specifying only target character identities, structures, and positions. The restoration prompt also lists the target characters in traditional reading order (right-to-left columns, top to bottom) for content verification. It instructs the editor to conservatively restore only damaged portions while matching nearby original brushwork and paper appearance, leaving intact regions unchanged, and avoiding the white background or printed font of the content image. All outputs are resized back to the original crop dimensions using Lanczos interpolation, and ACC, FID, and KID follow the protocol above.

For the controlled HDR28K evaluation, DiffHDR and RealHDR are trained on the official training split and evaluated on the official test split. Both methods receive identical target content and locations. We evaluate their direct full-crop outputs without replacing intact regions with ground-truth pixels.

\noindent\textbf{Human evaluation.}
Nine participants (6 male, 3 female, all familiar with historical documents) evaluate all 340 RealHDR-Bench samples in a blinded pairwise study, yielding 3{,}060 votes for each baseline comparison. Each trial presents the damaged input, target content, and two restorations in randomized order. Participants select the first result, the second result, or a tie for two criteria: glyph correctness and visual coherence. Glyph correctness measures whether the restored character structures match the targets. Visual coherence measures whether the restored regions are consistent with the surrounding ink, paper color, and texture.

\noindent\textbf{Font-likeness study.}
ACC cannot reveal whether a restored glyph inherits the handwriting of the page or simply reproduces the rendered font. We therefore conduct a separate blinded study with six raters across five methods (RealHDR, the three prior HDR methods, and Nano Banana Pro; GPT Image 2 is excluded because its low ACC of 0.524 already separates it from RealHDR). Each rater inspects 100 restored crops per method in randomized order without method names, yielding 600 votes per method (3{,}000 votes in total). Each trial shows only the restored output and the content image indicating the target characters, without the damaged input. Raters judge whether the restored target glyphs resemble a modern printed font rather than the surrounding historical script, and we report the percentage of font-like votes per method.

\subsection{Implementation Details}

We initialize RealHDR from FLUX.1-dev~\cite{blackforestlabs2024flux}. We adopt the key/value-only condition-token integration strategy of OminiControl~\cite{tan2024ominicontrol}, but not its positional offset scheme. The degraded-document, target-content, and radical-aware character conditions are appended to the key and value streams without introducing additional queries. We train rank-16 LoRA adapters with $\alpha=16$ at a resolution of $1024\times1024$. Target glyphs are resized to $128\times128$ and encoded as 2,048-dimensional features by the CCR-CLIP image branch~\cite{yu2023ccrclip}, which is pretrained through glyph and IDS alignment. RealHDR does not require IDS annotations during training or inference.

All image streams use the native FLUX spatial coordinates. At token-grid location $(i,j)$, the noisy, degraded-document, and target-content tokens share the identifier $(0,i,j)$. No stream-specific offset is added. For the $k$-th radical-aware token, we map the center of its target-character box to the token grid and assign the identifier $(0,c_k^y,c_k^x)$. Thus, each radical-aware token is spatially aligned with its corresponding target character.

We optimize the standard flow-matching objective for 40{,}000 steps using AdamW. The learning rate is $1\times10^{-4}$, and the effective global batch size is 16. Training uses BF16 precision and multiscale cropping with scale factors of $1.0$, $0.75$, and $0.5$. Each quantitative result is averaged over two independent runs with system-generated random seeds.

The experiments are implemented in PyTorch on Ubuntu. At inference, RealHDR uses \texttt{FlowMatchEulerDiscreteScheduler} with 20 sampling steps.

\begin{figure}[t]
    \centering
    \includegraphics[width=\columnwidth]{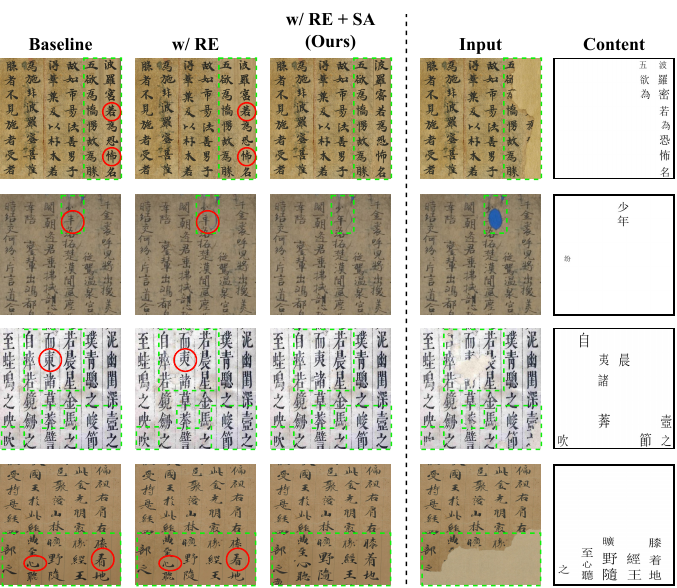}
    \caption{Additional qualitative ablation of radical encoding (RE) and spatial alignment (SA). Green boxes mark the target regions, and red circles indicate incorrectly restored characters.}
    \label{fig:supp-re-sa}
\end{figure}

\begin{figure}[t]
    \centering
    \includegraphics[width=0.8\columnwidth]{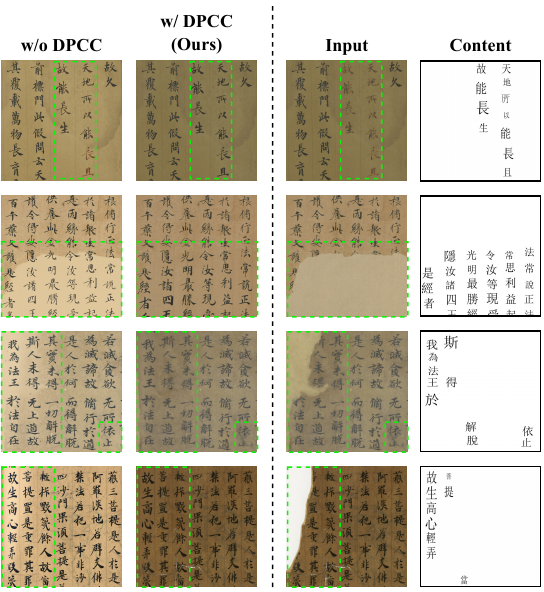}
    \caption{Additional qualitative ablation of DPCC. Green boxes mark the restoration regions.}
    \label{fig:supp-dpcc}
\end{figure}

\section{Additional Experimental Results}
\label{supp:additional-results}

\subsection{Controlled Comparison on HDR28K}

Table~\ref{tab:hdr28k-controlled} reports this controlled comparison. HDR28K is an external benchmark built from the data of DiffHDR and consists of small-patch, rule-based degradations, so it represents the setting most favorable to the competing method. Because both models share the same training split, the comparison isolates the effect of the restoration model from the effect of the training data. Under this setting, RealHDR raises target-character recognition accuracy from 0.7741 to 0.8341, a 6.0 percentage point gain on the most content-critical metric, and lowers LPIPS from 0.0384 to 0.0364. The two methods reach nearly identical FID (0.7499 vs.\ 0.7484), which is expected on this small-patch distribution where the appearance gap between methods is limited; the decisive difference lies in whether the restored glyphs are correct. Together with the cross-model results on RealHDR-Bench reported in the main paper, this confirms that the advantage of RealHDR stems from the model design and is not tied to our AIGC-based training data.

\begin{table}[t]
    \centering
    {\small
    \begin{tabular}{lcc}
        \toprule
        \textbf{Method} & \textbf{ACC}$\uparrow$ & \textbf{Font-like}$\downarrow$ \\
        \midrule
        DiffHDR & 0.641 & 0\% \\
        AutoHDR & 0.633 & 0\% \\
        UniHIR & 0.536 & 0\% \\
        Nano Banana Pro & 0.864 & 52\% \\
        \textbf{RealHDR (Ours)} & \textbf{0.876} & \textbf{0\%} \\
        \bottomrule
    \end{tabular}}

    \vspace{-4pt}
    \caption{Font-likeness evaluation on RealHDR-Bench. Font-like denotes the percentage of rater votes (600 per method) classifying the restored target glyphs in a crop as resembling a modern printed font rather than the surrounding historical script. ACC values for the HDR baselines are from the main comparison.}
    \label{tab:font-likeness}
    \vspace{-6pt}
\end{table}

\subsection{Comparison with Commercial Image Editors}

Table~\ref{tab:editor-baselines} compares RealHDR with commercial image editors on RealHDR-Bench. GPT Image 2 achieves an ACC of only 0.524, along with high FID (36.2) and KID (1.42). Nano Banana Pro approaches RealHDR in ACC (0.864 vs.\ 0.876), but exhibits substantially higher FID (33.6 vs.\ 28.0) and KID (1.26 vs.\ 0.80). This discrepancy indicates that its restorations deviate from the visual appearance of authentic historical documents.

Table~\ref{tab:font-likeness} clarifies the cause of this appearance gap. Across 600 votes per method, 52\% classify Nano Banana Pro's restored glyphs as resembling a modern printed font, compared with 0\% for RealHDR and all prior HDR baselines. General-purpose editors tend to reproduce target characters in a generic modern typeface rather than preserve the original script style, a stylistic mismatch that recognition-based ACC alone cannot capture. In contrast, RealHDR and dedicated HDR methods are supervised directly by authentic clean crops rather than rendered reference glyphs, enabling them to preserve stroke style, ink texture, and surrounding paper appearance. Taken together, Tables~\ref{tab:editor-baselines} and~\ref{tab:font-likeness} confirm that RealHDR achieves both the highest recognition accuracy and authentic document appearance, demonstrating that its ACC gains stem from faithful restoration rather than copying the rendered reference font.

\subsection{Additional Qualitative Results}

\noindent\textbf{Comparison with state-of-the-art methods.}
Figure~\ref{fig:supp-sota} presents nine additional comparisons under diverse real degradations. DiffHDR and AutoHDR often leave missing regions incomplete or recover only part of the target strokes. UniHIR also introduces visible artifacts in several cases. In contrast, RealHDR reconstructs more legible target characters while maintaining the surrounding paper tone and texture. These results further demonstrate the advantage of jointly using document context, target content, and spatially aligned radical guidance.

\noindent\textbf{Effect of damage-preserving color correction.}
Figure~\ref{fig:supp-dpcc} provides additional results for the DPCC ablation. Without DPCC, the restored regions often contain faded characters or paper tones that differ from the surrounding area. Training with DPCC produces clearer glyphs and more consistent appearance across all four cases. This result confirms that removing unintended color offsets from the training pairs provides more reliable supervision for restoration.

\noindent\textbf{Effect of radical encoding and spatial alignment.}
Figure~\ref{fig:supp-re-sa} further compares the condition-token baseline, RE alone, and the full model with RE and SA. The baseline and RE-only variant produce incorrect characters in several target regions. Spatial alignment resolves this ambiguity by anchoring each radical-aware token to its corresponding character center. The full model therefore recovers the intended glyphs more consistently, which verifies the effectiveness of SARE for structure-sensitive restoration.

\begin{figure}[t]
    \centering
    \includegraphics[width=1.0\columnwidth]{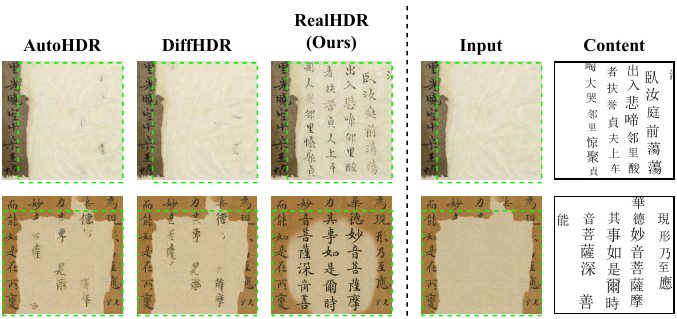}
    \caption{\textbf{Failure case under extensive material loss.} AutoHDR and DiffHDR recover little legible content in the missing regions. RealHDR reconstructs the target characters more completely, but restores the aged paper appearance only near the boundary of the missing region, leaving its interior close to the damaged input. Green boxes mark the restoration regions.}
    \label{fig:limitation}
\end{figure}

\section{Limitations}
\label{supp:limitations}

RealHDR is less reliable when material loss covers a large fraction of the input, as shown in Fig.~\ref{fig:limitation}. It recovers the target glyphs far more completely than competing methods, which restore little legible content in these regions. However, the aged paper appearance is reconstructed only near the boundary of the missing region. The interior largely retains the pale background of the damaged input, so the restored region does not fully blend into the tone and texture of the surrounding page.

This difficulty is inherent to historical document restoration rather than specific to our design. Extensive material loss leaves little local evidence, and contextual evidence propagates only a limited distance from the intact boundary, leaving the interior of a large missing region fundamentally under-constrained. Explicitly modeling global paper appearance, for example through source-conditioned texture priors or global appearance tokens, is a promising direction for narrowing this gap.

\clearpage

\end{document}